\documentclass[acmsmall]{acmart}
\usepackage{graphicx}
\usepackage{psfrag}
\usepackage{subfigure}
\usepackage{url}
\usepackage{stfloats}
\usepackage{amsmath}
\usepackage{epsfig}
\usepackage{algorithm, algorithmic}
\usepackage{color}
\usepackage{booktabs} 

\def\BibTeX{{\rm B\kern-.05em{\sc i\kern-.025em b}\kern-.08emT\kern-.1667em\lower.7ex\hbox{E}\kern-.125emX}}

\begin{document}

\title{Harnessing VLM for Enhanced Face Clustering on Connection Discovery}
\author{Ming Cheung}
\orcid{0000-0003-4646-1980}
\affiliation{%
 \institution{Hung Hing Printing}
 \country{Hong Kong, China}
}
\email{ming.cheung@hunghingprinting.com}


\renewcommand{\shortauthors}{M. Cheung}

\begin{abstract}
Connection discovered from social event images is useful for many applications, such as recommendations, community detection, and relationship mapping after initial clusters. 
Without properly clustered faces, the discovery is not possible. 
Face clustering remains a fundamental yet challenging task in computer vision, often suffering from errors such as false merges due to variations in pose, lighting, occlusion, and expression. 
This paper explores the novel application of Vision Large Language Models (VLMs), such as models from the series of Gemma and Qwen, to enhance face clustering performance by detecting ill-formed face clusters after initial clustering, such as faces from multi persons. 
A dataset is built from real usecases of face clusters from event images, including ill-formed clusters after clustering and pro-processes are applied, to simulate real applications.
A detailed analysis on the dataset is conducted to uncover the capabilities, in terms of the accuracy and runtime, in detecting ill-formed clusters from properly formed ones on different data sets. 
Among the diverse models, Qwen3VL:30b demonstrates the best performance in most tasks with a reasonable runtime, comparing to Qwen3VL smaller models and Gemma 4 models. 
In the Qwen3VL series, a larger model would have a shorter run time than small models, due to the length in the reasoning. 
The reasoning is also analyzed, showing that different models focus on different parts of the faces, such as faces, eyes and lips, based on the tasks. 
An analysis shows that a complete instruction in prompts is also crucial for a good performance. 
This work paves the way for more reliable face clustering systems in practical applications to detect different types of errors.
\end{abstract}

\ccsdesc[300]{Human-centered computing~Social media}
\ccsdesc[100]{Computing methodologies~Neural networks}

\keywords{Event Images, Face Clustering, Vision Language Models}
\maketitle
\section{Introduction}
\begin{figure}
\centering 
\includegraphics[width=3.5in]{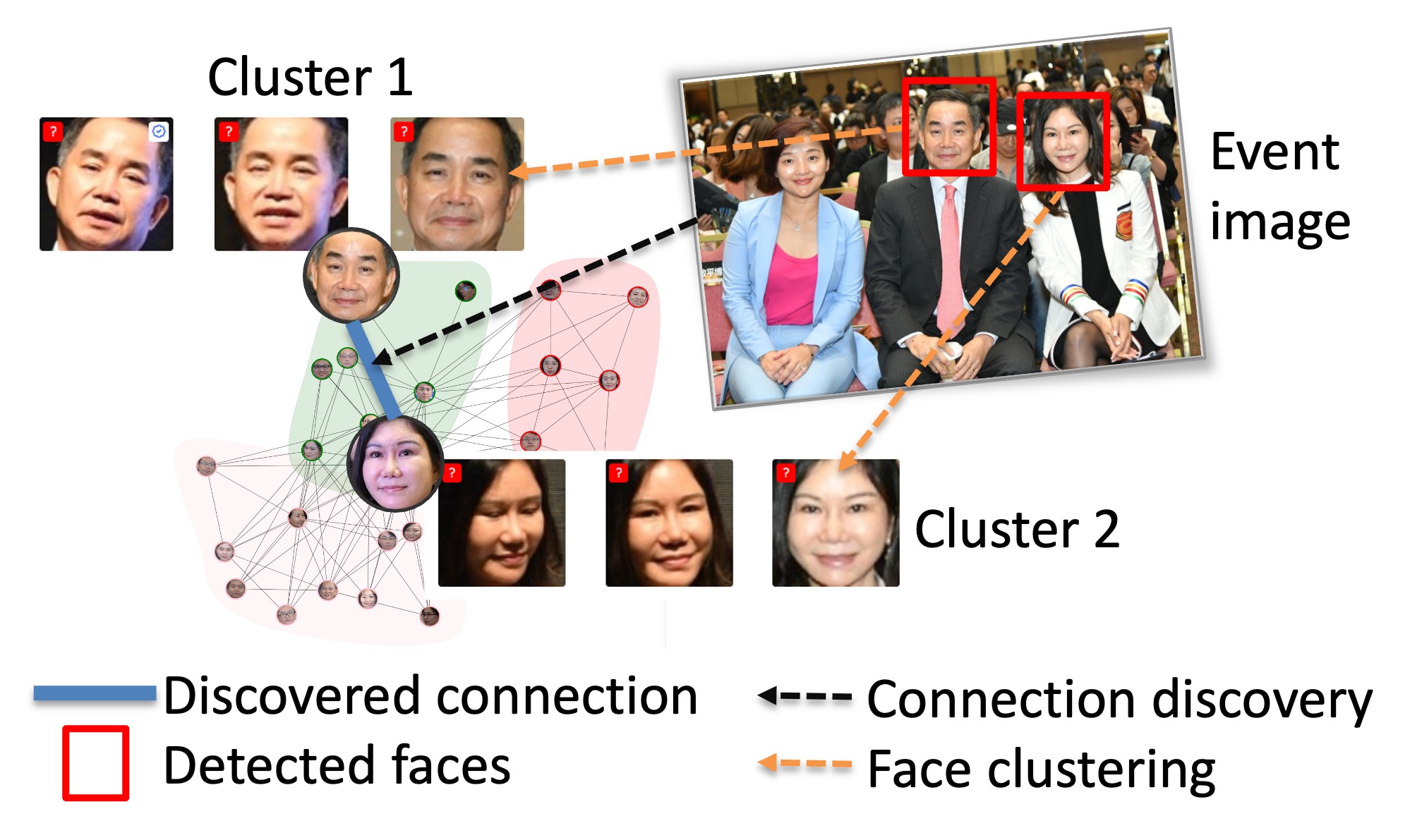} 
\caption{Social graph, clusters and images.}
\label{fig:socialGraph_cluster_image}
\end{figure}

\begin{figure}
\centering 
\includegraphics[width=5.5in]{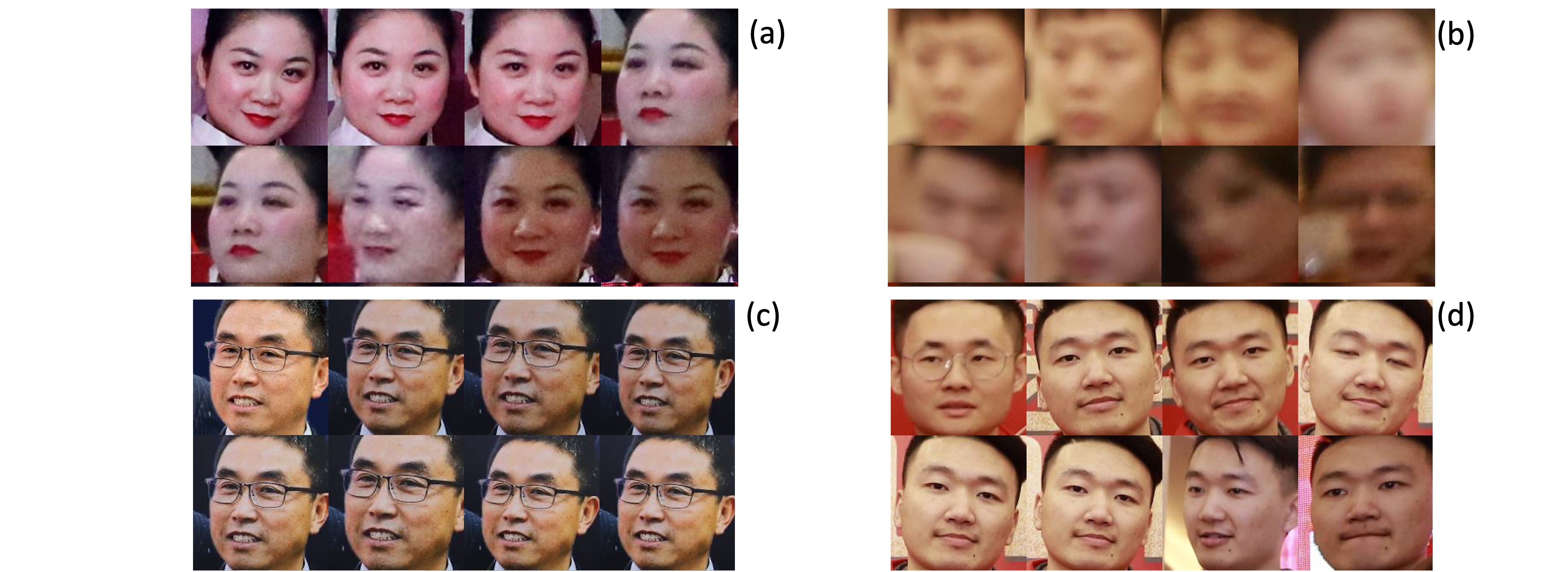} 
\caption{Examples of face clusters from \cite{cheung2023face}, cluster are formed: (a) properly, (b) with only low quality faces, (c) duplicated faces, (d) with faces from multiple persons.}
\label{fig:faceClusters}
\end{figure}

\noindent
Social graphs provide foundational utility for applications such as recommendation systems and community detection. 
Prior work demonstrates that these graphs can be derived from user interactions captured in event images \cite{cheung2023face}, exhibiting power-law distributions and community structures similar to those found on digital social media platforms \cite{cheung2021discovering}. Fig. \ref{fig:socialGraph_cluster_image} illustrates the pipeline for detecting interpersonal connections from event images, alongside the structural relationships between identity clusters, faces, and social connections. When faces are detected within images, the system groups them into distinct clusters to infer underlying social relationships. Because individual identities in event photography are typically unlabeled, the system must aggregate these faces by true identity without prior knowledge of the total number of unique individuals.
\\
\indent
Despite advancements in face recognition models, identity clustering remains problematic in unconstrained real-world environments. Traditional frameworks, including hierarchical, density-based (such as DBSCAN), or graph-based clustering techniques, operate exclusively on vector embeddings extracted from face recognition models. While preprocessing methods like temporal grouping and postprocessing constraints can mitigate errors \cite{cheung2023face}, the resulting pipelines remain susceptible to structural cluster degradation. Environmental variations in pose, illumination, occlusion, facial expression, age, and sensor quality introduce clustering errors. These errors primarily manifest as false merges, which group distinct identities together, or missed merges, which fail to aggregate the same identity across disparate capture conditions. Fig. \ref{fig:faceClusters}(a) illustrates a properly formed face cluster, whereas Fig. \ref{fig:faceClusters}(b)--(d) show examples of degraded clusters observed in baseline implementations \cite{cheung2023face}. Conventional embedding-based methods handle straightforward edge cases well, such as isolating low-quality images, but fail when distinguishing challenging instances, such as distinct individuals who share highly similar facial embeddings.
\\
\\
\\
\\
\indent
Vision Large Language Models (VLMs) \cite{qwen35,bai2025qwen3vl,steiner2024paligemma} present an alternative paradigm for addressing these limitations. By coupling visual encoders with large-scale language models, VLMs exhibit multimodal reasoning capabilities that allow them to evaluate facial images as semantically rich visual entities rather than isolated feature vectors. Consequently, these models can evaluate visual similarity, verify identity consistency, and identify structural clustering errors using contextual logic. This study presents a systematic evaluation of VLM capabilities in optimizing face clustering pipelines for social event photography. Specifically, this research addresses three core questions: First, how can VLMs be structured to identify and categorize specific face clustering errors? Second, to what degree do VLMs increase the structural reliability of the resulting face clusters? Third, what precise prompting strategies and internal reasoning mechanisms drive VLM efficacy in these tasks?
To address these questions, this paper introduces three contributions:
\begin{enumerate}
\item A evaluation dataset derived from real-world event photography clusters, incorporating standard preprocessing, baseline clustering algorithms, and postprocessing constraints to replicate production deployment challenges;
\item A comparative performance analysis of the Qwen and Gemma model series in identifying degraded face clusters, establishing that qwen3-vl:30b balances computational latency and detection accuracy optimally;
\item An empirical evaluation of prompt engineering techniques and model reasoning behaviors, demonstrating that explicit, highly structured prompts are necessary to achieve stable error detection.
\end{enumerate}
Experimental results show that VLM-assisted verification identifies degenerate clusters reliably, improving overall downstream clustering metrics. Integrating multimodal reasoning into the pipeline offers a verifiable path toward interpretable and robust face clustering systems.
The remainder of this paper is organized as follows. Section 2 reviews related literature in face clustering and contemporary VLM implementations. Section 3 outlines the architecture of the two evaluated VLM series and defines their integration into the clustering pipeline. Section 4 evaluates error detection performance across varying levels of cluster degradation, and Section 5 evaluates the impact of prompt structure on model accuracy. Section 6 analyzes the internal reasoning steps of the VLMs, Section 7 provides a broader discussion of the theoretical implications, and Section 8 concludes the paper.

\section{Related Works}
\label{sec:related_works}
\noindent
There are numerous applications related to social graphs, ranging from recommendation \cite{konstas2009social} and tie prediction \cite{wang2011human} to group decision making \cite{zhou2019social}. 
Event photography serves as a primary data source for mapping these social connections \cite{cheung2021discovering}, as physical interactions during events imply underlying connections. 
However, a significant portion of participants remain unidentified in raw images, preventing direct recognition. 
To discover connections under these conditions, systems must first extract face embeddings and subsequently group identical individuals under unique labels.
This grouping relies on face clustering pipelines \cite{yen2009cluster} that utilize subspace learning, graph-based techniques, or contextual metadata. 
Elhamifar and Vidal \cite{elhamifar2013sparse} developed sparse subspace clustering, whereas Xiao et al. \cite{xiao2014weighted} introduced weighted block-sparse low-rank representations for video-based face clustering. 
Incorporating social and contextual cues from photo albums improves identity matching \cite{lee2011face, wu2010improving, xia2014face}. 
Similarly, human-in-the-loop architectures \cite{zhang2014context} and pairwise constraints \cite{otto2015efficient, shi2018face, liu2021learn} reduce identity errors.
Despite these developments, conventional methods depend heavily on low-level visual similarity, making them sensitive to variations in pose, illumination, and occlusion.
\\
\indent
Deep unsupervised clustering addresses these limitations by optimizing feature representations and cluster assignments simultaneously \cite{xie2016unsupervised, yang2016joint}. 
This approach enables unsupervised visual feature extraction \cite{caron2018deep} through architectures such as Gaussian mixture variational autoencoders \cite{dilokthanakul2016deep} and joint convolutional autoencoders \cite{guo2017deep}. 
Other iterations enforce feature drift compensation \cite{hsu2017cnn} or structure the underlying feature space to optimize k-means performance \cite{yang2017towards}.
Recent frameworks integrate language models to guide the clustering process. 
This includes conditioning image clusters on text criteria \cite{kwon2023image, stephan2024text}, applying gradient-based language assistance \cite{peng2025provable}, and utilizing ClusterLLM \cite{zhang2023clusterllm}. 
Further developments deploy weak supervision via contrastive learning \cite{yang2024tec}, memory-augmented cluster management \cite{zhu2025llm}, or text-driven classification prompts \cite{huang2025text}. 
However, these deep and language-assisted models lack explicit facial attribute awareness, which compromises their accuracy when resolving ambiguous identities or noisy data.
\\
\indent
Vision-Language Models (VLMs) introduce semantic interpretations to visual clustering tasks \cite{arminio2025leveraging, minderer2022simple}. 
Within the face processing domain, multimodal architectures like FaceLLM \cite{shahreza2025facellm} and multi-agent frameworks like FaceScanPaliGemma \cite{aldahoul2026facescanpaligemma} improve facial attribute recognition. 
Additionally, VerLM conducts face verification while outputting text explanations to justify its verification decisions \cite{hannan2026verlm}.
Despite these advancements, VLMs have not been integrated into structured face clustering pipelines to detect or correct identity mismatches within established clusters. 
This omission limits clustering reliability when processing unconstrained, large-scale datasets. 
This paper introduces a unified framework that utilizes VLMs to systematically identify and correct clustering anomalies, quantifying the precision gains provided by semantic language models during the clustering process.

\section{Vision-Language Models (VLMs)}
Vision-language models integrate vision encoders with large language models to jointly process visual and textual inputs.
his architecture enables multi-modal understanding, zero-shot reasoning, and textual description generation from images. 
This section outlines the specific models evaluated in this study and describes their integration into the face clustering workflow.


\subsection{Qwen Series}
The Qwen family, developed by Alibaba Cloud, consists of multi-modal models trained on diverse textual and visual datasets to support interleaved text, image, and video inputs \cite{qwen35}. 
The specialized vision-language variant, Qwen3-vl, incorporates dynamic resolution processing to improve detailed image description, visual question answering, and multi-modal reasoning \cite{bai2025qwen3vl}. 
The model family spans open-weighted parameter scales from 2B to 235B. 
To evaluate performance boundaries viable for local deployment, this study utilizes the Qwen3-vl \footnote{available: https://ollama.com/library/qwen3-vl} variant across three scales: "qwen3-vl:30B", "qwen3-vl:8B" and "qwen3-vl:4B"

\subsection{Gemma Series}
Gemma, developed by Google DeepMind, is a family of open-weights models built on the architecture of the Gemini series. 
While the primary models target text processing, the family includes the Gemma 4 vision-enabled extensions, which combine the base language model with visual encoders to support object detection, image captioning, and multi-modal reasoning \cite{steiner2024paligemma}. 
The parameter sizes for these vision variants extend up to 31B parameters\footnote{available: https://ollama.com/library/gemma4}, demonstrating performance in interpreting facial attributes and scene contexts. 
For the analysis in this paper, "gemma4:31B", "gemma4:4B" and "gemma4:2B" are selected from Gemma 4 series.

\subsection{Face Clustering using VLMs}
Traditional face clustering workflows rely on deep feature extractors, such as FaceNet \cite{schroff2015facenet}, to generate embeddings that are subsequently grouped via clustering algorithms like DBSCAN \cite{guo2020density}. 
These pipelines can be augmented by co-occurrence constraints to refine cluster boundaries \cite{cheung2023face}. 
However, embedding-based approaches often degrade when processing low-resolution images, motion blur, duplicate faces, or distinct individuals with high facial similarity, as illustrated in Fig.~\ref{fig:faceClusters}.
Vision-language models provide a post-clustering verification and refinement layer to mitigate these errors, as a critic model \cite{dong2025rag} to detect them.
Following initial embedding-based grouping, the VLM reviews individual clusters to identify structural anomalies or false positives that escape conventional distance metrics. as shown in Fig.~\ref{fig:faceClusters}. 
\\
\indent
This study evaluates models within the 30B parameter range to establish a balance between local execution constraints on commercial hardware and the analytical capacity required to interpret subtle facial features, accessories, and environmental cues. 
The subsequent sections analyze the efficacy of these models in detecting specific categories of ill-formed clusters.

\section{Analytics with VLMs}
\noindent
This section evaluates the analytical utility of vision-language models (VLMs) across different cluster conditions. 
The initial discussion describes the derivation and composition of the evaluation dataset. 
Subsequent sections detail the environmental configurations, comparative baseline models, and analytic results across three specific defect detection tasks, as well as results on different settings.

\subsection{Dataset}
\noindent
The evaluation data is adapted from the dataset in \cite{cheung2023face}, which was generated from face clustering outputs \footnote{available: https://www.kaggle.com/datasets/cheungming/social-event-face-recognition}. 
The source images were captured across several distinct social events featuring diverse participant groups. 
Facial regions were detected using multitask cascaded convolutional networks \cite{zhang2016joint} and encoded into vector embeddings via FaceNet \cite{schroff2015facenet}. 
These embeddings underwent a three-stage pipeline consisting of pre-processing, initial clustering, and post-processing.
Pre-processing comprised three sequential operations: face filtering via a trained classifier to eliminate low-quality, blurred, or dark faces; 
time grouping to merge facial captures within narrow temporal windows; 
and a duplication check to remove near-identical images captured within seconds of one another. 
Initial clustering was performed by applying density-based spatial clustering of applications with noise (DBSCAN) to the face embeddings. 
Post-processing refined these initial groups by enforcing co-occurrence constraints to prevent faces from the same source image from sharing a cluster, executing k-nearest neighbor majority voting to assign isolated data points, and verifying cluster quality to reject poorly defined groups.
Following the clustering pipeline, faces were randomly sampled from each cluster and manually classified into four distinct categories: single, multi, bad, and duplicate, as illustrated in Fig. \ref{fig:faceClusters}. 
The single designation represents well-formed clusters containing a single identity. 
The remaining categories represent three structural defects. Defects classified as bad are detectable via statistical image properties, whereas multi and duplicate clusters present higher classification difficulty because the constituent faces share similar embedding spaces. 
The final labeled evaluation set contains 116 single clusters, 10 multi clusters, 12 bad clusters, and 15 duplicate clusters. 
Rather than utilizing randomly selected faces, this composition specifically challenges the VLMs with cluster configurations that confound conventional facial analysis algorithms.

\subsection{Environments and Settings}
\noindent
Experiments were executed on a Mac Studio equipped with an M1 Max processor and 32 GB of unified memory. 
Models were hosted and queried locally via the Ollama interface. The analytical objective is to differentiate well-formed clusters from ill-formed clusters. 
Consequently, clusters labeled as single map to a target class of 0, whereas clusters labeled as multi, bad, or duplicate map to a target class of 1.
Classification performance is assessed using precision (p) and recall (r), defined as:
\begin{equation}
\label{eq:precision}
p = \frac{t_p}{t_p + f_p}
\end{equation}
\begin{equation}
\label{eq:recall}
r = \frac{t_p}{t_p + f_n}
\end{equation}
where $t_p$ represents the number of ill-formed clusters correctly identified as class 1, $f_p$ denotes the number of single clusters incorrectly identified as class 1, and $f_n$ is the number of ill-formed clusters incorrectly identified as class 0. 
High values for both metrics indicate accurate class separation. 
High recall paired with low precision indicates that the model identifies most ill-formed clusters at the expense of a high false-positive rate among well-formed clusters. 
Conversely, high precision paired with low recall indicates a conservative model that minimizes false positives but fails to detect most structural defects. 
To evaluate this trade-off, the $F1$ score \cite{rijsbergen1979information} is used to compute the harmonic mean:
\begin{equation}
\label{eq:F1}
F1 = \frac{2pr}{p+r}
\end{equation}
Each defect condition was evaluated independently by pairing the specific ill-formed clusters exclusively with the single cluster dataset. 
The complete prompt templates for each task are detailed in the appendix. 
Prompts constrained the model output to a structured JSON format containing the target class key (i.e., multi, bad, or duplicate). 
Responses that exceeded a 300-second timeout or failed to adhere to the requested JSON schema were discarded. 
Queries were repeated until four successful trials were recorded for each cluster. For each evaluation instance, eight faces from the target cluster were structured into an input image grid for the VLM.

\subsection{Detecting Bad}
\begin{figure}
\centering
\includegraphics[width=5.5in]{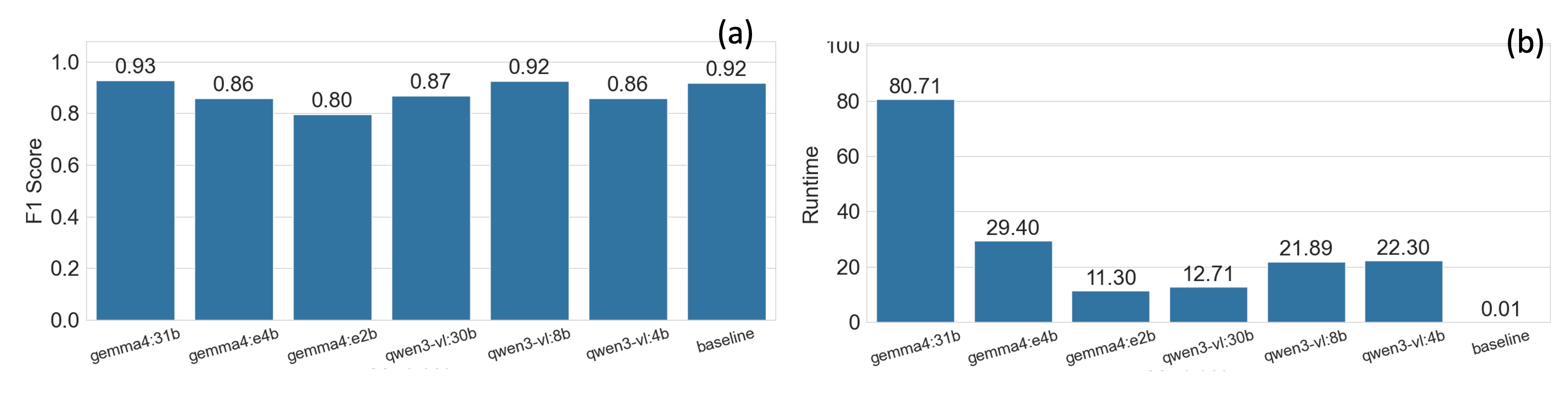}
\caption{Classification results for bad cluster detection: (a) $F1$ score, (b) runtime.}
\label{fig:resBad}
\end{figure}

\noindent
Fig. \ref{fig:resBad} illustrates the comparative accuracy and computational efficiency of the evaluated models against the baseline approach. Fig. \ref{fig:resBad}(a) displays model accuracy via the $F1$ score, and Fig. \ref{fig:resBad}(b) displays the runtime. To establish an empirical benchmark, the baseline approach converts each cropped face to grayscale and computes the Laplacian variance to measure edge sharpness. A crop is flagged as blurry if its variance falls below a threshold value of 100. A cluster is classified as bad only if every constituent face in the input grid satisfies this blurriness criterion, ensuring the entire sample set lacks sufficient structural definition for downstream tasks.
As shown in Fig. \ref{fig:resBad}(a), the gemma4:31b model achieves the highest classification performance with an $F1$ score of 0.93. This performance is closely matched by both qwen3-vl:8b and the heuristic baseline, which each achieve an $F1$ score of 0.92. The qwen3-vl:30b model demonstrates comparable utility with an $F1$ score of 0.87, while gemma4:e4b and qwen3-vl:4b both register a score of 0.86.
The lowest $F1$ is observed in gemma4:e2b, which returns an $F1$ score of 0.80.
Fig. \ref{fig:resBad}(b) reveals distinct trade-offs regarding computational latency. 
Although gemma4:31b yields the highest accuracy, it requires a maximum run time of 80.71 seconds per cluster. Conversely, the baseline approach executes in 0.01 seconds while maintaining competitive accuracy. 
Among the models, qwen3-vl:30b and gemma4:e2b exhibithighly compressed runtimes of 12.71 seconds and 11.30 seconds, respectively.
The remaining configurations, gemma4:e4b (29.40seconds), qwen3-vl:8b (21.89seconds), and qwen3-vl:4b (22.30 seconds), occupy a moderate operational latency range. These results suggest that while large parameter models maximize classification accuracy, traditional heuristic methods offer matching accuracy with negligible latency when defects are defined by low-level pixel features.

\begin{figure}
\centering
\includegraphics[width=5.5in]{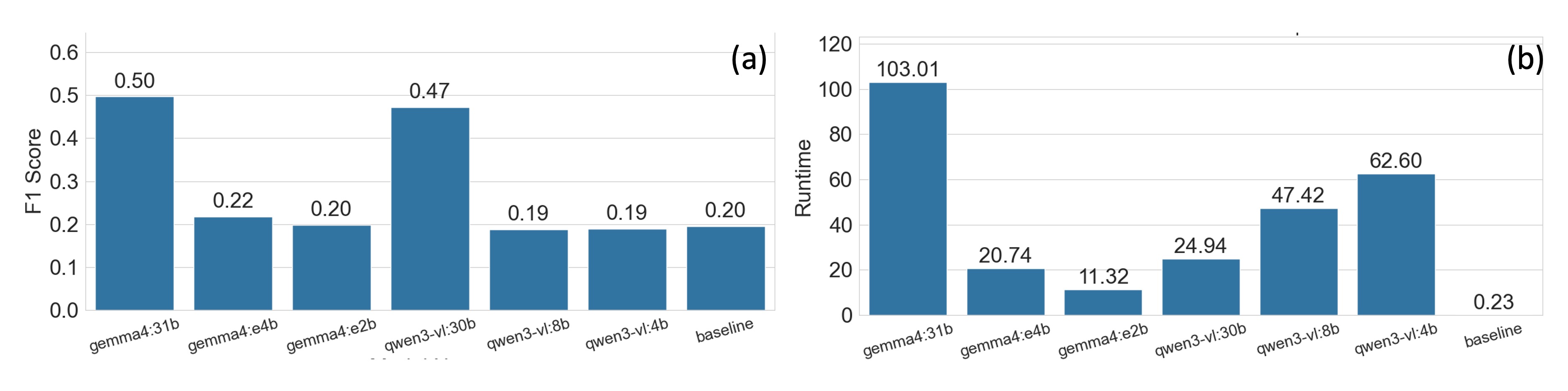}
\caption{Classification results for duplicate cluster detection: (a) $F1$ score, (b) runtime.}
\label{fig:resDuplicate}
\end{figure}
\subsection{Detecting Duplicate}
\noindent
The comparative results for detecting duplicate face clusters are shown in Fig. \ref{fig:resDuplicate}. Fig. \ref{fig:resDuplicate}(a) outlines the $F1$ scores, and Fig. \ref{fig:resDuplicate}(b) reports the execution runtimes. The baseline approach utilizes FaceNet \cite{schroff2015facenet} to extract feature vectors for every face in the input grid, followed by a pairwise calculation of cosine similarity. If the average similarity score across all pairs exceeds 0.6, the cluster is flagged as a duplicate, indicating a high probability of near-identical images or identical subject poses within the sample.
According to Fig. \ref{fig:resDuplicate}(a), gemma4:31b yields the highest accuracy with an $F1$ score of 0.50, slightly exceeding the 0.47 score achieved by qwen3-vl:30b.
In contrast, the smaller parameter variants—including gemma4:e4b, gemma4:e2b,qwen3-vl:8b, and qwen3-vl:4b—demonstrate lower accuracy, with $F1$ scores clustered between 0.19 and 0.22. The baseline approach achieves an $F1$ score of 0.20, indicating limited utility when identifying duplicate images within pre-clustered sets.
Computational latency profiles detailed in Fig. \ref{fig:resDuplicate}(b) reveal significant operational differences. 
The gemma4:31b model requires an execution time of 103.01 seconds to achieve it accuracy. 
By comparison, qwen3-vl:30b completes the task in 24.94 seconds; this runtime represents a substantial latency reduction while retaining approximately 94\%of the accuracy of the leading model.
The gemma4:e2b model records the shortest runtime among the language models at 11.32 seconds. 
The baseline approach is the fastest overall at 0.23 seconds, though its predictive performance falls below that of the larger vision-language models.
These results indicate that larger parameter sizes are necessary to maintain classification utility on duplicate detection tasks. 
For practical applications, qwen3-vl:30b provides a balanced operational profile by reducing latency relative to gemma4:31b with minimal degradation in $F1$ score. 
A counter-intuitive trend is observed within the Qwen architecture: the smaller variants (qwen3-vl:4b at 62.60 seconds and qwen3-vl:8b at 47.42 seconds) require more time to complete the task than the larger qwen3-vl:30b model. 
This pattern occurs because the smaller models generate longer token sequences prior to convergence, neutralizing their higher per-token processing speeds. This behavior does not appear in the Gemma model configurations.
\begin{figure}
\centering
\includegraphics[width=5.5in]{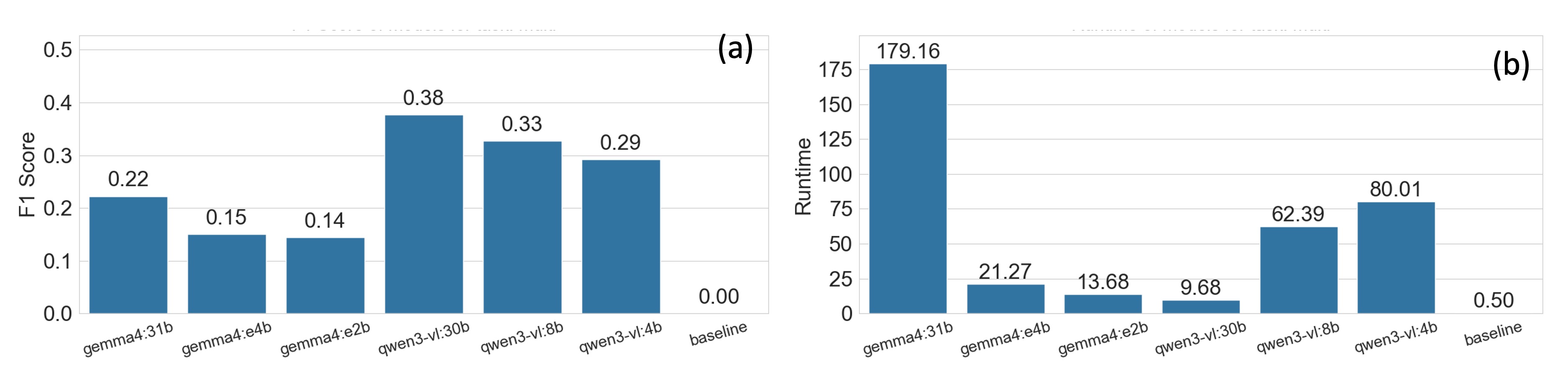}
\caption{Classification results for multi cluster detection: (a) $F1$ score, (b) execution runtime.}
\label{fig:resMulti}
\end{figure}
\subsection{Detecting Multi}
\noindent
Fig. \ref{fig:resMulti} characterizes model performance when identifying clusters containing multiple unique identities. Fig. \ref{fig:resMulti}(a) evaluates accuracy using the $F1$ score, and Fig. \ref{fig:resMulti}(b) illustrates the corresponding execution runtimes. 
The baseline approach leverages FaceNet embeddings to represent facial features, applying the DBSCAN clustering algorithm to the resulting pairwise cosine distance matrix. If DBSCAN identifies more than one distinct sub-cluster, the system flags the input as containing multiple identities.
As shown in Fig. \ref{fig:resMulti}(a), qwen3-vl:30b achieves the highest classification accuracy with an $F1$ score of 0.38. The smaller Qwen variants display a direct, parameter-dependent decline in performance, with qwen3-vl:8b scoring 0.33 and qwen3-vl:4b falling to 0.29. The Gemma models perform poorly in this task; gemma4:31b returns an $F1$ score of 0.22, while gemma4:e4b and gemma4:e2b decrease to 0.15 and 0.14, respectively. 
The baseline approach fails to generate correct predictions, resulting in an $F1$ score of 0.00. This failure stems from the underlying dataset composition: because these faces have already passed through an initial clustering pipeline, their vector embeddings are highly similar despite representing distinct identities. Consequently, conventional distance-based clustering algorithms cannot resolve these sub-clusters.
Fig. \ref{fig:resMulti}(b) demonstrates that gemma4:31b incurs a high computational cost, requiring 179.16 seconds of execution time per cluster.
The smaller Gemma variants require shorter runtimes of 21.27 seconds (gemma4:e4b) and 13.68 seconds (gemma4:e2b).
Within the Qwen series, qwen3-vl:30b processes the input grid in 9.68 seconds, outperforming both qwen3-vl:8b (62.39seconds) and qwen3-vl:4b (80.01 seconds).
This confirms that scaling down model capacity does not inherently guarantee reduced execution latency. The baseline method executes near-instantaneously at 0.50 seconds but provides no analytical value.
Thus,qwen3-vl:30b represents the most effective model configuration for this task, securing the highest $F1$ score alongside an optimized latency profile. The results indicate that VLMs can resolve complex multi-identity clusters that confound conventional embedding-based algorithms.


\begin{figure}
\centering
\includegraphics[width=5.5in]{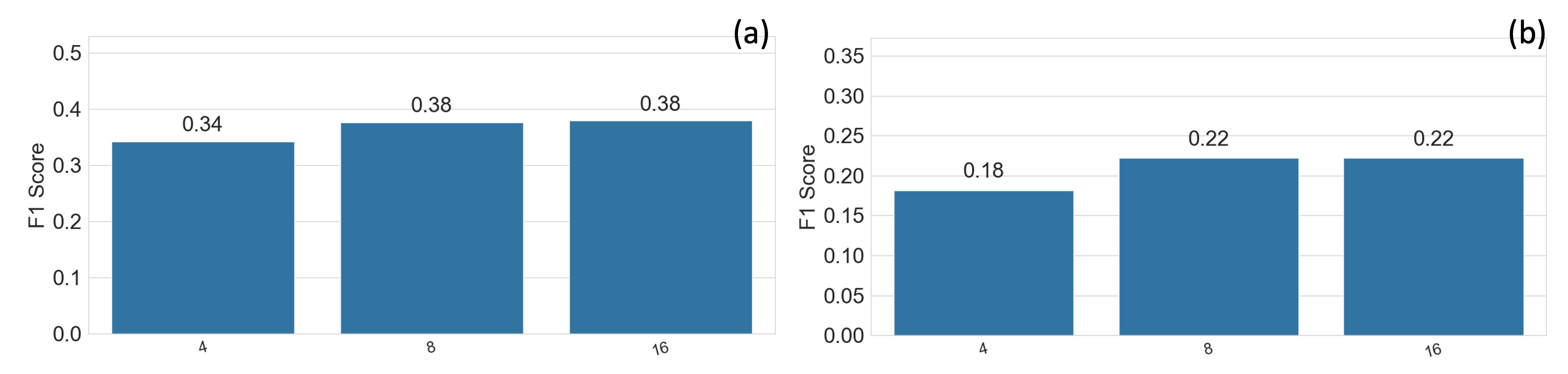}
\caption{Classification performance across varying input face counts during multi cluster detection: (a) qwen3-vl$:30b,(b)gemma4:$31b.}
\label{fig:different_input_no}
\end{figure}

\subsection{Number of Input Images in a Checker}
\noindent
This section evaluates how varying the number of constituent faces in the input grid impacts VLM classification behavior. 
Increasing the image count expands the contextual information available to the model, but it also increases the risk of visual clutter or distraction. Experiments were conducted to map the relationship between input image density, classification accuracy, and execution runtime.
Fig. \ref{fig:different_input_no}(a) plots the $F1$ score against input image counts for the qwen3-vl:30b model during multi cluster detection. 
Configured with 4 input images, the model achieves an $F1$ score of 0.34. 
Expanding the grid to 8 images improves accuracy, raising the $F1$ score to 0.38. 
However, further expansion to 16 images yields an identical $F1$ score of 0.38, indicating that classification accuracy plateaus beyond the 8-image threshold.
Fig. \ref{fig:different_input_no}(b) shows a similar performance trajectory for the gemma4:31b model under identical task conditions. 
An input size of 4 images yields an $F1$ score of 0.18. 
Increasing this parameter to 8 images raises the $F1$ score to 0.22. 
Paralleling the trends observed with the Qwen architecture, doubling the input allocation to 16 images results in no additional performance gains, with the $F1$ score remaining static at 0.22. Across both model families, scaling from 4 to 8 images provides a measurable improvement in predictive accuracy, whereas scaling from 8 to 16 images yields diminishing returns. 
These results suggest that an input density of 8 images represents an optimal configuration for balancing data context and classification performance.


\begin{figure}
\centering
\includegraphics[width=5.5in]{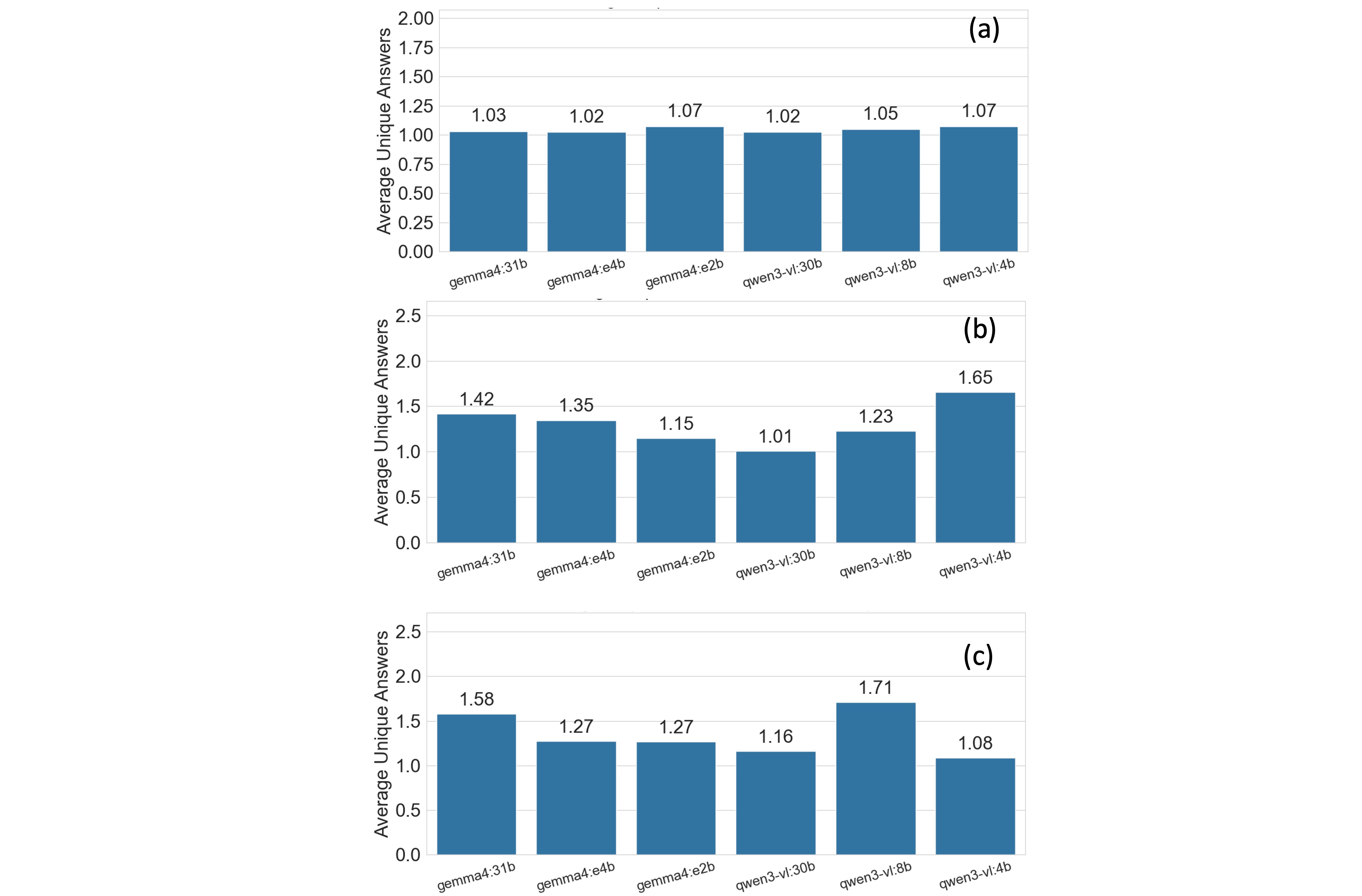}
\caption{Output consistency across models for three distinct detection tasks: (a) bad, (b) duplicate, (c) multi.}
\label{fig:consistence}
\end{figure}

\subsection{Consistence}
\noindent
This section analyzes the stochastic variability of VLM outputs across repeated identical trials. 
Because these models are non-deterministic, decoding operations, such as beam search \cite{pryzant2023automatic}, can generate divergent responses for identical inputs. 
Low token probabilities during generation typically increase response diversity across multiple calls\cite{cheung2025hallucination}. 
Notably, high generation consistency does not imply high classification accuracy, as a model may consistently generate incorrect classifications.
Fig. \ref{fig:consistence} displays the average number of unique answers generated by each model across four independent trials for the three detection tasks. 
This metric quantifies the operational stability of the models' structured outputs. 
Fig. \ref{fig:consistence}(a) displays strong convergence among all architectures during bad cluster detection, with the average number of unique answers tightly bounded between 1.02 and 1.07. 
This tight clustering indicates that models produce consistent outputs when evaluating simpler, feature-level tasks.
Fig. \ref{fig:consistence}(b) outlines consistency scores for the duplicate detection task. 
The qwen3-vl:8b model exhibits the highest output diversity with an average of 1.65 unique answers, followed by gemma4:31b at 1.42.
Conversely, qwen3-vl:30b demonstrates high stability, averaging 1.01 unique answers per cluster. 
The Gemma and Qwen series reveal opposing behaviors: larger Gemma models display higher output variation than their smaller counterparts, whereas the Qwen series exhibits a reverse relationship between model scale and response variance.
In Fig. \ref{fig:consistence}(c), the models demonstrate moderate variance in output diversity during multi cluster detection. 
The qwen3-vl:8b model produces the highest variation with an average of 1.71 unique answers, followed closely by gemma4:31b at 1.58.
The qwen3-vl:4b model exhibits the lowest diversity, averaging 1.08 unique answers.
The empirical evidence shows that less complex tasks, such as ill cluster detection, generate lower response variability than more complex detection tasks.
While qwen3-vl:30b maintains the highest overall consistency, the influence of model scale on response stability varies between the two architectural families.

\section{Prompt engineering analysis}
\begin{figure}
\centering
\includegraphics[width=5.5in]
{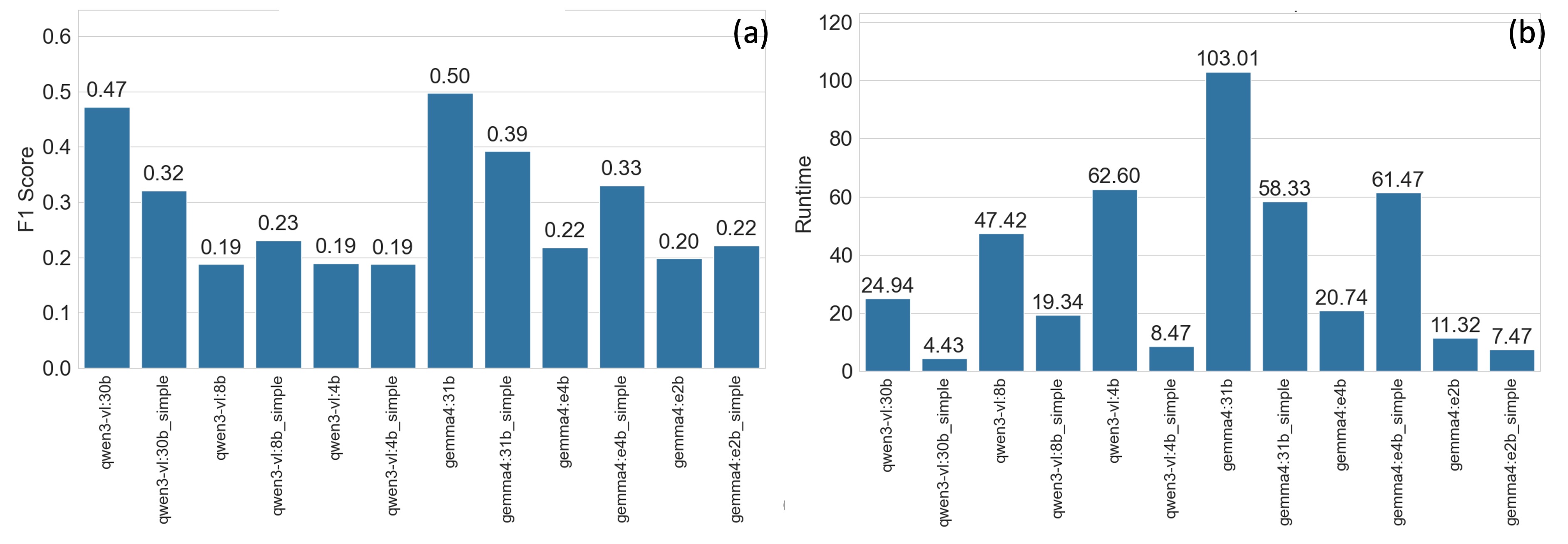}
\caption{Results of proper and simple prompts on detecting duplicates: (a) $F1$, (b) runtime.}
\label{fig:different_prompts_duplicate}
\end{figure}

\noindent
Prompt structure directly influences the detection of anomalous faces within clusters. To quantify this effect, this analysis compares the performance of detailed operational instructions against simplified direct queries. The simplified prompts query the model on the presence of anomalies within a cluster, returning a binary response in JSON format without evaluation guidance. Full prompt structures are detailed in the Appendix. Figures~\ref{fig:different_prompts_bad} through \ref{fig:different_prompts_multi} present the evaluation metrics, where panel (a) tracks the $F1$ score and panel (b) records the runtime.

This section studies how the prompt affects the detection, by comparing complex prompt with simple and direct prompt.
Simple prompts are used in comparing the complex prompts in the previous section.
The simple prompts ask directly whether there are bad/duplicate/multi faces in the clusters, and return a json to indicate the yes and no, without any instructions on how to evaluate the image.
The full prompts are in the appendix.
Fig. \ref{fig:different_prompts_bad}, Fig. \ref{fig:different_prompts_duplicate} and Fig. \ref{fig:different_prompts_multi} show the detection results on bad, duplicate and multi, respectively.
Figure (a) presents the $F1$ Score achieved by each model, while Figure (b) shows the Runtime associated with each model.

\begin{figure}
\centering
\includegraphics[width=5.5in]{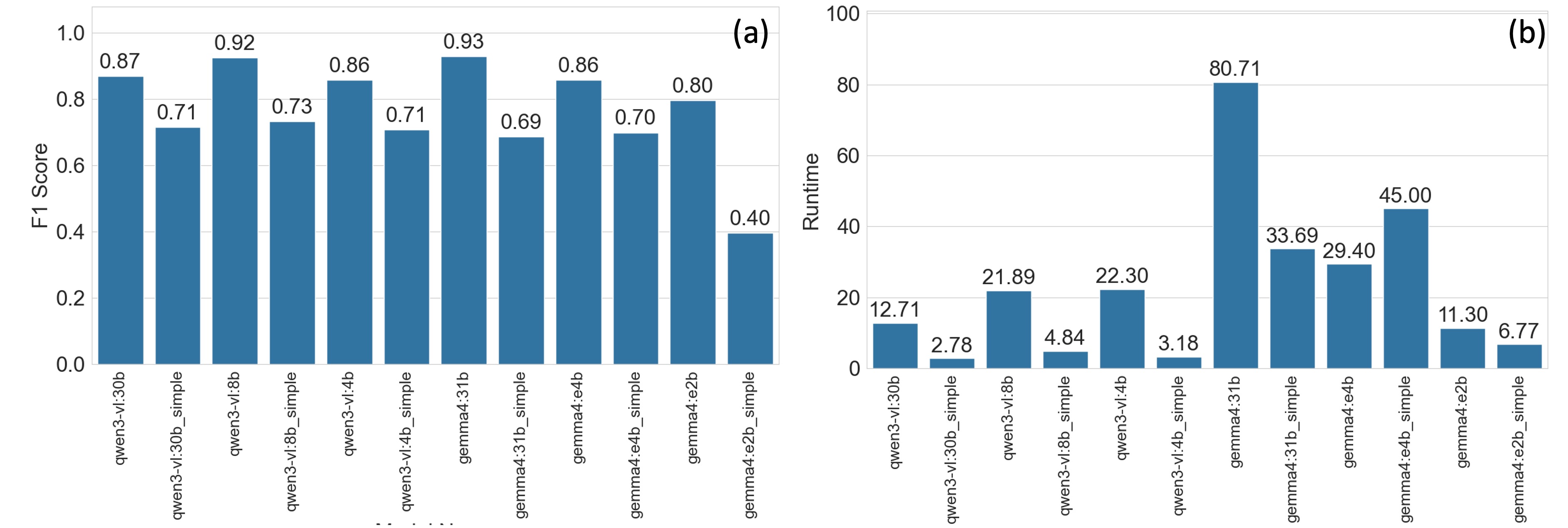}
\caption{Results of proper and simple prompts on detecting poor-quality instances: (a) $F1$, (b) runtime.}
\label{fig:different_prompts_bad}
\end{figure}

\subsection{Detecting Bad}
As shown in Figure~\ref{fig:different_prompts_bad}(a), the detailed prompt yields the highest accuracy, with gemma4:31b reaching an $F1$ score of 0.93. 
The qwen3-vl variants follow sequentially: the 8b model scores 0.92, the 30b model scores 0.87, and the 4b model scores 0.86. 
The base gemma4:e4b and gemma4:e2b models achieve scores of 0.86 and 0.80. 
Transitioning to a simplified prompt structure degrades classification accuracy across all tested models. 
The qwen3-vl:8b\_simple variant drops to 0.73, while both the 30b and 4b simple variants decline to 0.71. 
Similarly, gemma4:31b\_simple scores 0.69, gemma4:e4b\_simple achieves 0.70, and gemma4:e2b\_simple exhibits the lowest accuracy at 0.40.
Fig.~\ref{fig:different_prompts_bad}(b) illustrates the corresponding reduction in computational latency when using simple prompts. 
The baseline gemma4:31b model requires 80.71 seconds per execution, whereas gemma4:31b\_simple requires 33.69 seconds. 
This efficiency pattern persists across the Qwen architectures. 
The qwen3-vl:30b runtime falls from 12.71 seconds to 2.78 seconds, the 8b model falls from 21.89 seconds to 4.84 seconds, and the 4b variant drops from 22.30 seconds to 3.18 seconds. 
The gemma4 small-scale configurations present non-uniform behavior; gemma4:e4b runtime increases from 29.40 to 45.00 seconds under the simple condition, whereas gemma4:e2b reduces latency from 11.30 seconds to 6.77 seconds. 
These metrics indicate a distinct trade-off between classification accuracy and computational velocity, indicating that while detailed prompts are essential for maximizing $F1$ scores, simplified prompt engineering offers massive runtime savings that may be preferable for time-sensitive or resource-constrained applications, for easier tasks, such as, detecting blur

\subsection{Detecting Duplicates}
\noindent
For duplicate detection, Figure~\ref{fig:different_prompts_duplicate}(a) shows that gemma4:31b achieves an $F1$ score of 0.50, and qwen3-vl:30b achieves 0.47. 
Simplifying the prompt reduces the accuracy of these larger models: gemma4:31b\_simple declines to 0.39, and qwen3-vl:30b\_simple falls to 0.32. 
This trend deviates in smaller models. The qwen3-vl:8b\_simple performance rises to 0.23 compared to 0.19 for its detailed counterpart, while both configurations of qwen3-vl:4b maintain a fixed score of 0.19. 
The gemma4:e4b model scores 0.22, rising to 0.33 when simplified; gemma4:e2b exhibits a minor increase from 0.20 to 0.22.
As shown in Fig.~\ref{fig:different_prompts_duplicate}(b), simplified prompts generally decrease execution times. 
The baseline gemma4:31b requires 103.01 seconds, which drops to 58.33 seconds under the simple condition. 
Similarly, qwen3-vl:30b latency decreases from 24.94 seconds to 4.43 seconds. 
The smaller Qwen models mirror this trend: the 8b model latency decreases from 47.42 to 19.34 seconds, and the 4b model drops from 62.60 to 8.47 seconds. 
For the remaining architectures, gemma4:e4b shows an anomalous latency increase from 20.74 to 61.47 seconds, whereas gemma4:e2b follows the typical pattern, reducing from 11.32 to 7.47 seconds. 
These data suggest that detailed context is vital for stabilizing performance in complex classification tasks.

\begin{figure}
\centering
\includegraphics[width=5.5in]{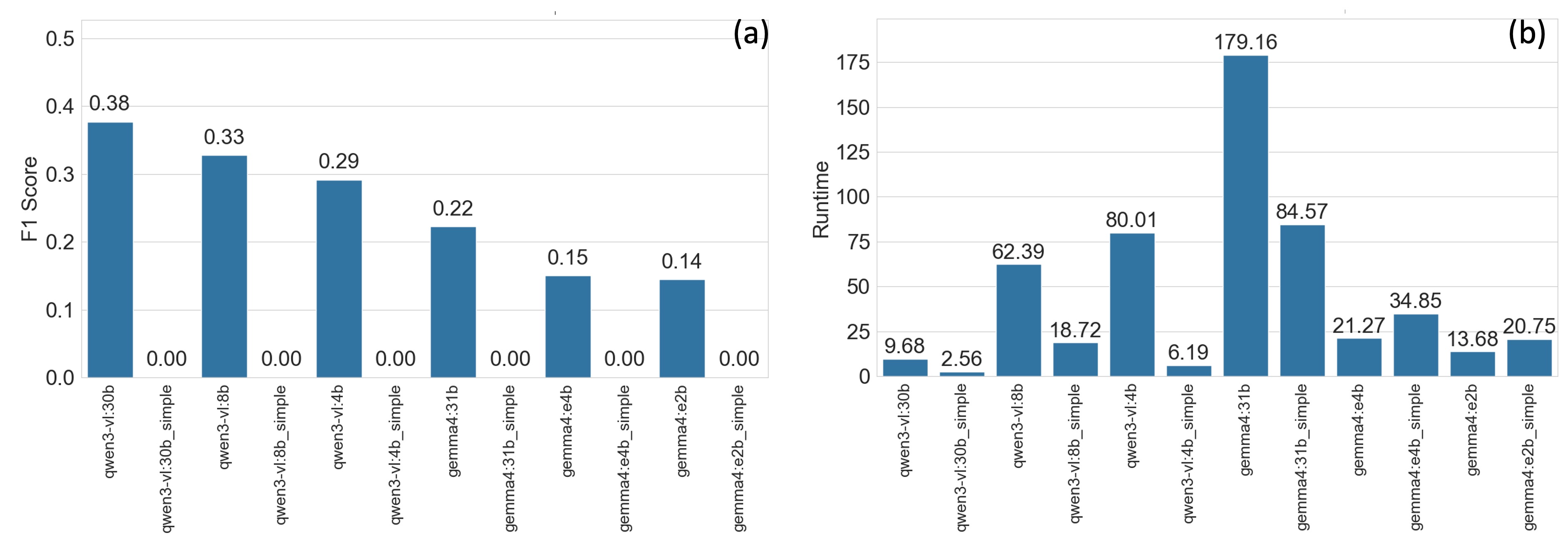}
\caption{Results of proper and simple prompts on detecting multi-face instances: (a) $F1$, (b) runtime.}
\label{fig:different_prompts_multi}
\end{figure}

\subsection{Detecting Multi}
\noindent
In multi-face detection, Figure~\ref{fig:different_prompts_multi}(a) indicates that qwen3-vl:30b achieves the highest baseline performance with an $F1$ score of 0.38. 
The remaining models with detailed prompts perform sequentially lower: qwen3-vl:8b achieves 0.33, qwen3-vl:4b achieves 0.29, gemma4:31b achieves 0.22, gemma4:e4b scores 0.15, and gemma4:e2b records 0.14. 
The transition to simple prompts causes a complete performance collapse, reducing the $F1$ scores of all model variants to 0.00.
As shown in Fig.~\ref{fig:different_prompts_multi}(b), this accuracy loss is accompanied by reduced latency in larger architectures but elevated latency in smaller models. 
For example, gemma4:31b runtime falls from 179.16 to 84.57 seconds, and qwen3-vl:30b drops from 9.68 to 2.56 seconds. 
The qwen3-vl:8b and 4b models also exhibit latency reductions to 18.72 and 6.19 seconds, respectively. 
Conversely, gemma4:e4b latency increases from 21.27 to 34.85 seconds, and gemma4:e2b increases from 13.68 to 20.75 seconds. 
These findings indicate that while simple prompts minimize processing overhead for larger models, they omit the contextual instructions necessary to execute high-complexity visual tasks.
\\
\indent
Regarding to all results with complete and simple prompts, they show a consistent pattern across different model sizes.
The "simple" prompts offer significantly lower latency while reducing predictive accuracy. 
Utilizing simplified prompt structures drastically reduces operational latency—often by an order of magnitude—but causes a noticeable decline in predictive performance, culminating in a total collapse to a 0.00 $F1$ score in detecting multi. 
In simple tasks, such as detecting bad, a simple prompt is good enough to detect them.
However, in more complicated cases, a complex prompt is necessary to boost the performance of the VLMs.
For smaller LLMs, the trends are not the same.
Qwen3-vl:8b\_simple is better than qwen3-vl:8b, while qwen3-vl:4b\_simple is the same as qwen3-vl:4b.

\section{Thinking Analysis}
To evaluate the internal variables driving model predictions, this section analyzes the keyword frequencies within the generated reasoning tokens. 
The methodology applies regular expression pattern matching to isolate and quantify specific anatomical, structural, and demographic terms embedded in the reasoning text. 
This extraction tracks target tokens corresponding to facial features (e.g., eyes, nose, mouth, jaw) and broader structural attributes (e.g., hair, glasses, skin) to map the visual elements prioritized by the vision-language models (VLMs). 
The frequency of these words is noted, and the results are shown in this section.

\begin{figure}
\centering
\includegraphics[width=5.5in]{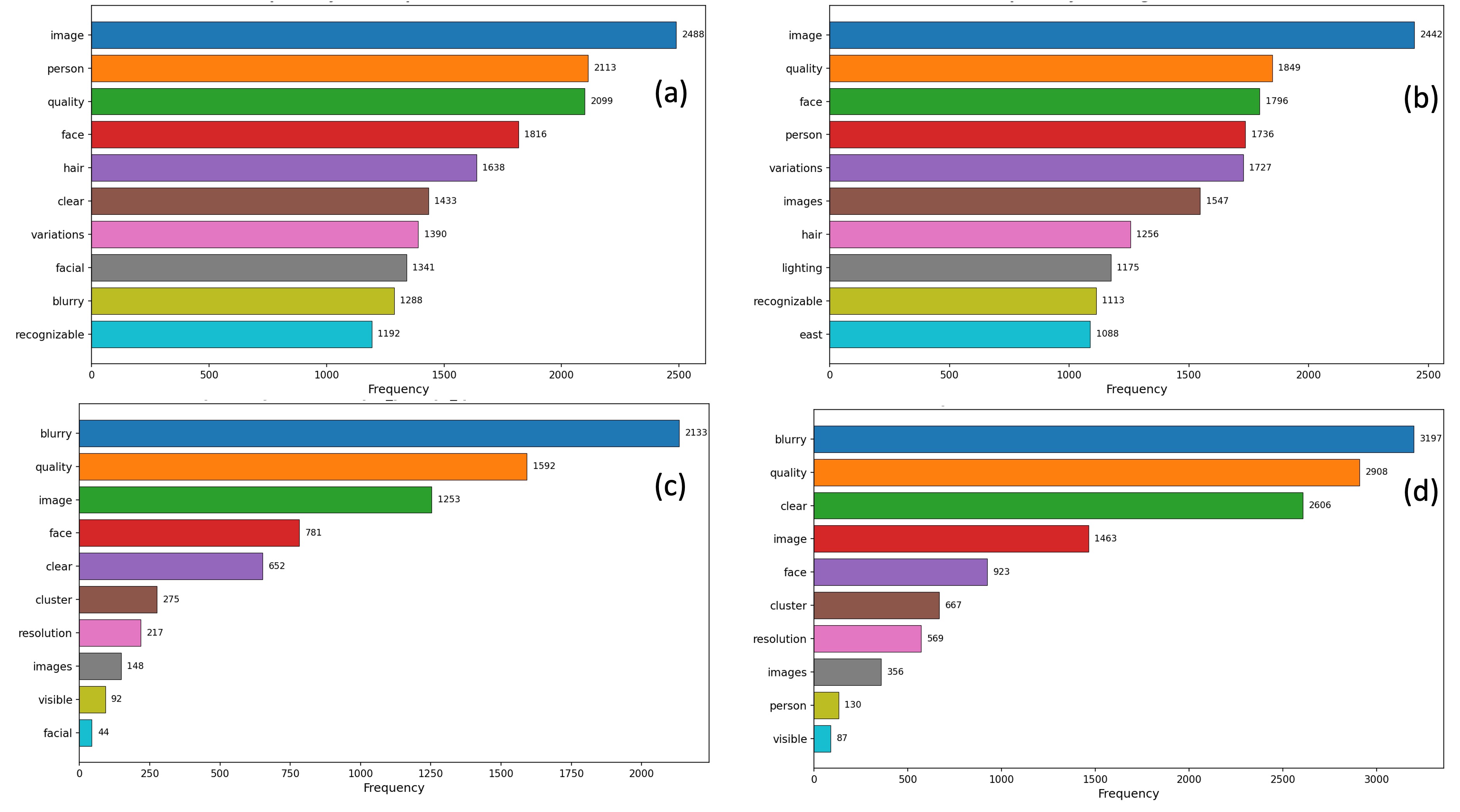}
\caption{Detected keywords in reasoning during low-quality image detection: (a) qwen3-vl:30b with complex prompt, (b) gemma4:31b with complex prompt, (c) qwen3-vl:30b with simple prompt, (d) gemma4:31b with simple prompt.}
\label{fig:Thinking_bad}
\end{figure}

\subsection{Detecting Bad}
Fig. \ref{fig:Thinking_bad} plots the frequency distributions of descriptive keywords across four model configurations, demonstrating distinct variations in reasoning patterns when identifying low-quality images. 
Fig. \ref{fig:Thinking_bad}(a) and \ref{fig:Thinking_bad}(b) display results from qwen3-vl:30b and gemma4:31b using complex prompts, while Fig. \ref{fig:Thinking_bad}(c) and \ref{fig:Thinking_bad}(d) reflect their respective outputs using simple prompts.
The complex prompt configurations in Figures \ref{fig:Thinking_bad}(a) and (b) exhibit a broad distribution of semantic terms, where ''image,'' ''person,'' and ''face'' occur with the highest frequency. 
This pattern indicates that the detailed instructions direct both models toward generalized object recognition and comprehensive feature extraction. 
However, their secondary keyword rankings diverge: the Qwen3 model focuses primarily on anatomical terms, whereas the Gemma4 model tracks a more diverse set of descriptors, including ''recognisable'' and ''east.''
\\
\indent
Conversely, the simple prompt trials shown in Fig. \ref{fig:Thinking_bad}(c) and (d) shift toward localized technical quality indicators. 
In these configurations, ''blurry'' becomes the dominant descriptor, reaching a peak frequency of 3,197 in the Gemma4 trial in Fig. \ref{fig:Thinking_bad} (d). 
The high incidence of adjacent terms such as ''quality,'' ''clear,'' and ''resolution'' confirms that the simple prompt constrains the model reasoning to surface-level image fidelity and degradation artifacts.
While these keywords focus directly on quality defects, this narrower reasoning path yields lower detection accuracy than the complex prompt configurations.

\begin{figure}
\centering
\includegraphics[width=5.5in]{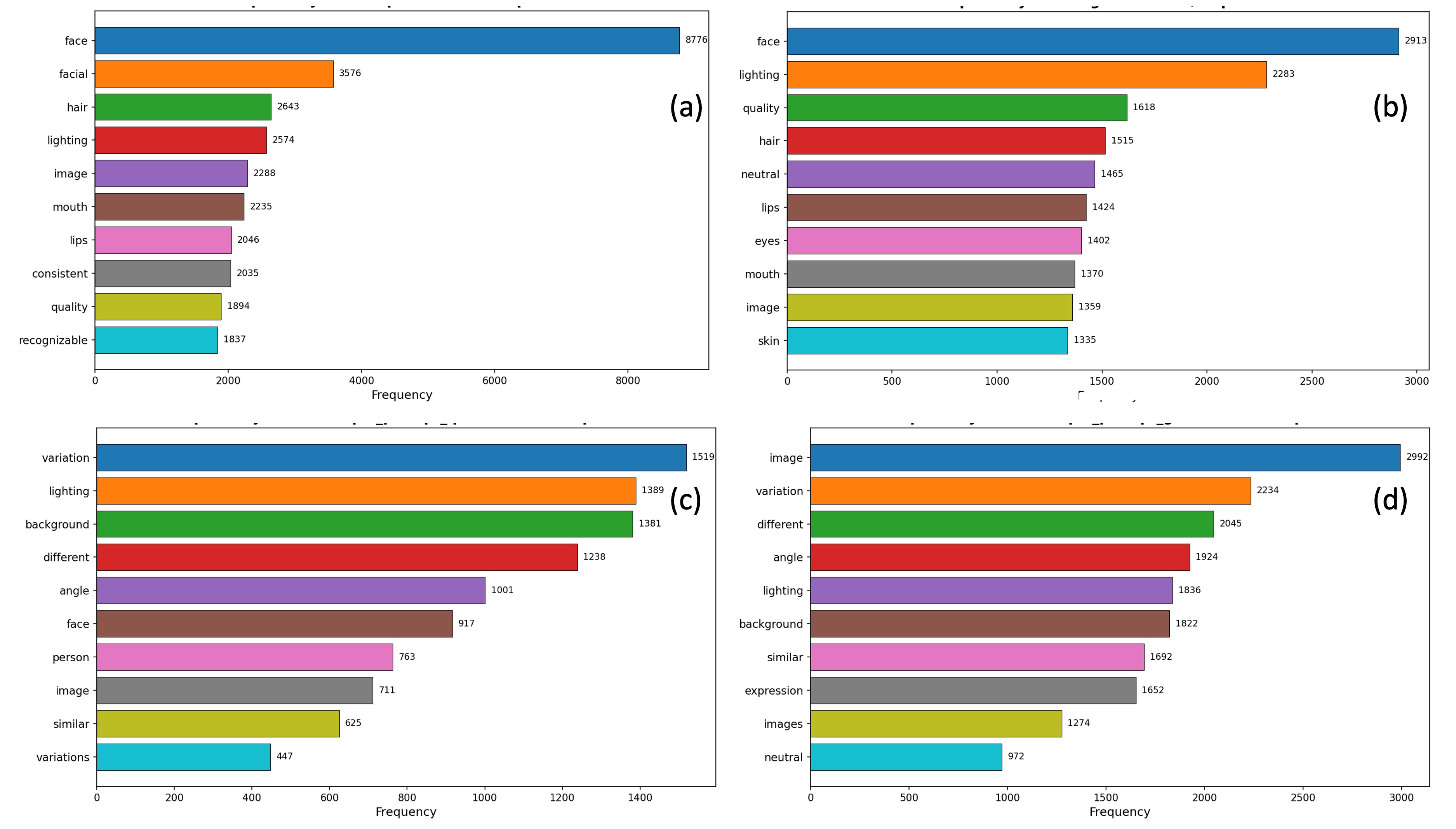}
\caption{Detected keywords in reasoning during duplicate detection: (a) qwen3-vl:30b with complex prompt, (b) gemma4:31b with complex prompt, (c) qwen3-vl:30b with simple prompt, (d) gemma4:31b with simple prompt.}
\label{fig:Thinking_duplicate}
\end{figure}

\subsection{Duplicate detection}
This section evaluates how prompt complexity shifts reasoning focuses during duplicate image detection, with results detailed in Fig. \ref{fig:Thinking_duplicate}. 
Fig. \ref{fig:Thinking_duplicate}(a) and (b) show the complex prompt performance for qwen3-vl:30b and gemma4:31b, while Figures \ref{fig:Thinking_duplicate}(c) and (d) display the simple prompt alternatives.
The complex prompt configuration for qwen3-vl:30b: Fig. \ref{fig:Thinking_duplicate}a is dominated by the token ''face'' ($8,776$ instances), indicating a strict analytical focus on localized facial geometry. 
By contrast, the remaining three configurations, Figures \ref{fig:Thinking_duplicate} b, c, and d, shift toward situational and environmental variations. 
Secondary descriptors such as ''lighting,'' ''background,'' ''angle,'' and ''variation'' replace direct anatomical terms, meaning these models prioritize extrinsic environmental contexts over intrinsic facial structures. 
Furthermore, the prominence of comparative terms like ''different,'' ''similar,'' and ''expression'' under the simple prompts in Figures \ref{fig:Thinking_duplicate}(c) and (d) indicates that the models evaluate transient facial expressions rather than invariant identities. 
This unguided focus explains the performance drop observed when removing detailed prompt constraints, as the models track expression changes instead of maintaining identity consistency across image pairs.

\begin{figure}
\centering
\includegraphics[width=5.5in]{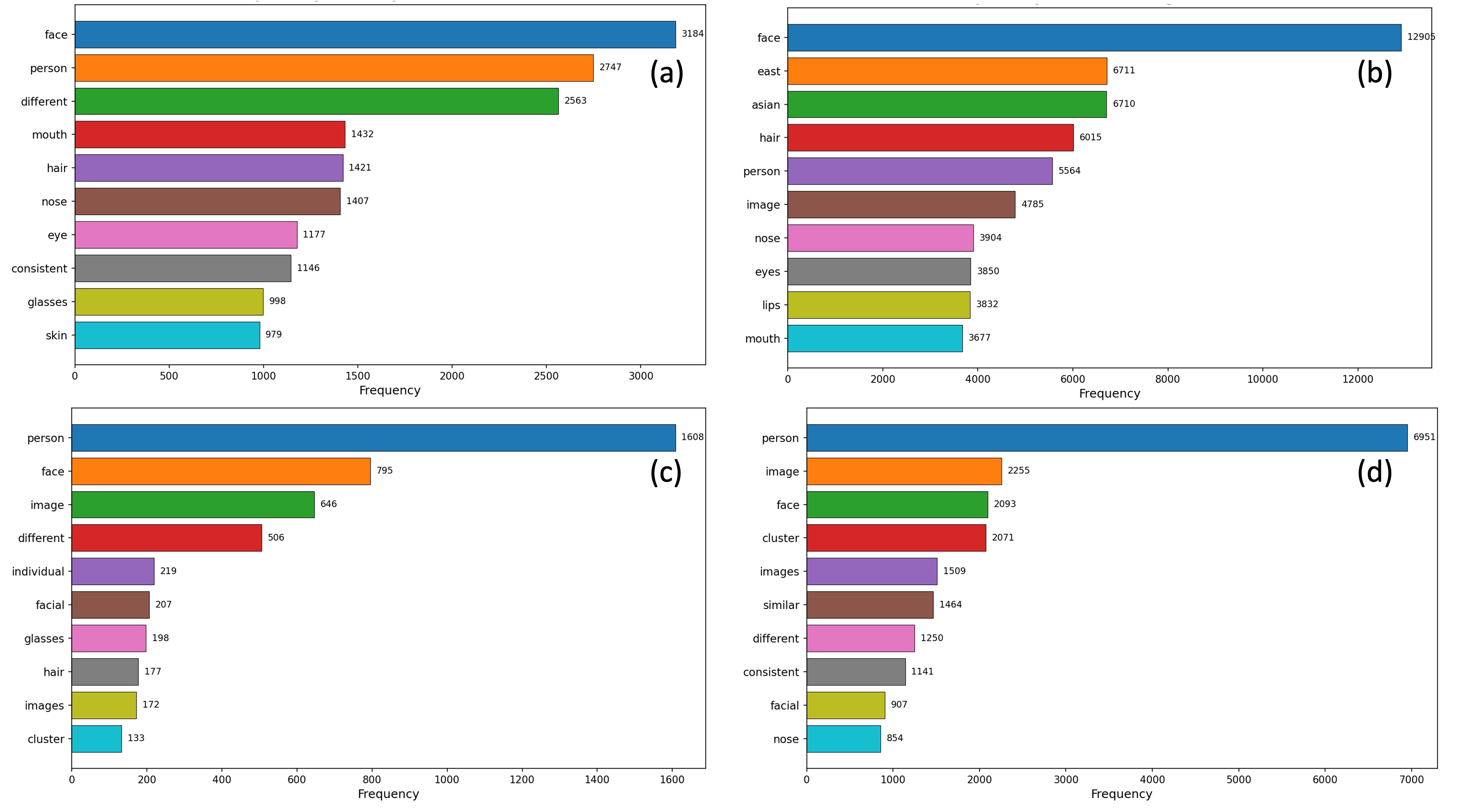}
\caption{Detected keywords in reasoning during multi-face detection: (a) qwen3-vl:30b with complex prompt, (b) gemma4:31b with complex prompt, (c) qwen3-vl:30b with simple prompt, (d) gemma4:31b with simple prompt.}
\label{fig:Thinking_multi}
\end{figure}

\subsection{Detecting Multi}
Fig. \ref{fig:Thinking_multi} compares the reasoning tokens generated during multi-face image detection under complex and simple prompt constraints. Across all four trials, ''person'' and ''face'' remain the primary anchors of the distribution, establishing a consistent human-centric baseline. 
A specific divergence occurs in the complex-prompt Gemma4 configuration (Fig. \ref{fig:Thinking_multi}b), which records a higher frequency of demographic descriptors like ''east'' and ''asian'' than its counterparts. 
This distribution shows that the complex prompt biases gemma4:31b toward geographic or ethnic sorting metrics rather than simple anatomical counts. 
In comparison, the Qwen3 model maintains a uniform distribution of baseline features—including ''mouth,'' ''nose,'' and ''eye''—regardless of whether it receives a complex or simple prompt, in Fig. \ref{fig:Thinking_multi} (a) and (c).
The simple-prompt Gemma4 configuration in Fig. \ref{fig:Thinking_multi} (d) blends these anatomical features with relational tokens like ''cluster,'' ''similar,'' and ''different.''
This syntax implies that the simple-prompt Gemma4 configuration shifts from basic individual counting to a proximity-based comparative grouping mechanism.
\\
\indent
In conclusion, these keyword distributions map a clear transition from isolated feature tracking to demographic classification and relational clustering. 
The subsequent section details the systematic limitations and error modes identified across these reasoning paths to outline future optimization vectors.

\section{Discussion}
\noindent
This section evaluates the structural and algorithmic limitations of the present analysis, followed by a systematic error analysis of the model outputs.

\subsection{Limitations}
\noindent
The evaluation of Vision Large Language Models (VLMs) for identifying ill-formed face clusters reveals several constraints that affect the generalizability and operational deployment of this approach.
First, the experimental dataset focus on event photography. 
The source imagery comprises social gatherings characterized by frontal facial orientations, moderate lighting variations, and standard group interactions.
The performance of the proposed method remains unverified in more demanding visual domains, including low-resolution surveillance footage, wide-angle crowd scenes, or celebrity photography featuring extreme head poses.
Second, the prompt structures were engineered through iterative manual experimentation. 
This empirical tuning process introduces a potential optimization bias toward the tested architectures (the Gemma and Qwen series), which may limit performance reproducibility when these models are deployed under strict zero-shot conditions or alternative prompting frameworks.
Third, computational throughput constrains practical implementation.
While large-scale models such as Qwen3VL-30B achieve high detection accuracy, the inference latency per cluster is high. 
Verifying an expansive photographic repository using these models introduces substantial computational overhead. 
Fine-tuning smaller, task-specific VLMs represents a potential mitigation strategy to reduce this processing bottleneck.


\begin{figure}[htbp]
  \centering
  \includegraphics[width=\linewidth]{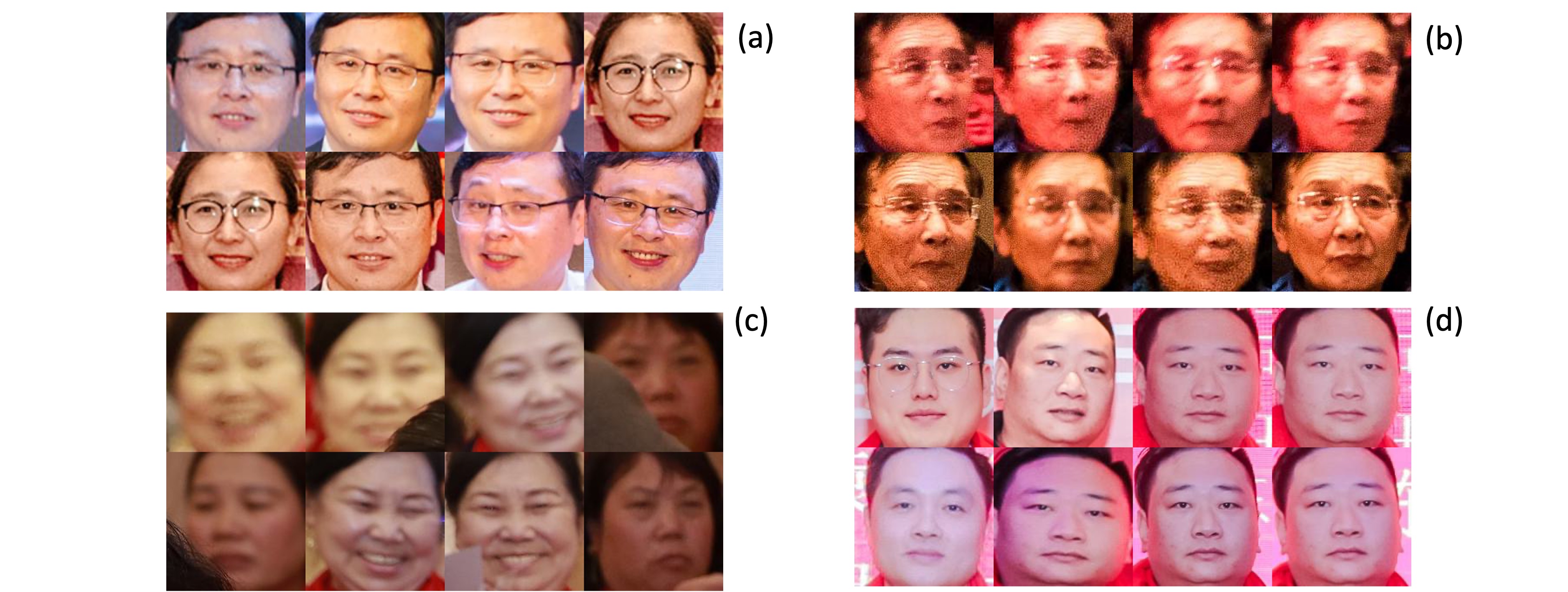}
  \Description{A four-panel grid showing failure cases of vision-language models, labeled a through d.}
  \caption{Error analysis of VLMs in face cluster auditing. (a) Both qwen3-vl:30b and gemma4:31b fail to detect a multi-face intrusion. (b) qwen3-vl:30b misclassifies a well-formed cluster due to heavy image noise and red lighting. (c) The smaller qwen3-vl:4b identifies the intrusion missed by qwen3-vl:30b. (d) qwen3-vl:30b identifies the intrusion missed by qwen3-vl:4b.}
  \label{fig:error}
\end{figure}

\subsection{Error case analysis}
\noindent
A systematic review of the failure modes across different model architectures and parameter scales identifies four distinct operational vulnerabilities, illustrated in Fig.~\ref{fig:error}.
As shown in Fig.~\ref{fig:error}(a), the high-capacity qwen3-vl:30b and gemma4:31b models both fail to identify a multi-face intrusion, incorrectly categorizing a mixed-identity group as a uniform, single-identity cluster. 
This indicates a baseline vulnerability to subtle cross-identity similarities.
Conversely, Fig.~\ref{fig:error}(b) isolates an issue regarding sensitivity to low-level image degradation. 
In this instance, qwen3-vl:30b misclassifies a well-formed cluster as corrupted or anomalous, conflating sensor noise and chromatic distortion with identity duplication.
Fig.~\ref{fig:error}(c) and Fig.~\ref{fig:error}(d) indicate that larger parameter scales do not systematically reduce error rates. 
In Fig.~\ref{fig:error}(c), the 30B parameter model fails to flag a multi-face cluster that the smaller 4B parameter model successfully identifies. 
This performance relationship reverses in Fig.~\ref{fig:error}(d), where the 4B model misses a multi-face anomaly that the 30B model detects.
\\
\indent
These discrepancies indicate that smaller architectures may exploit localized, pixel-level features to identify superficial structural mismatches. 
Larger models rely instead on high-level semantic abstractions, which can inadvertently obscure fine-grained facial variations when subjects share similar demographic attributes. 
The evaluation fidelity of these models remains sensitive to dataset distribution shifts, environmental noise, and non-linear scaling behaviors, requiring more precise multi-modal alignment strategies for fine-grained facial analysis tasks.

\section{Conclusion}
\label{sec:conclusion}
\noindent
This paper presented an approach to refining face clustering in complex event images by using Vision Large Language Models (VLMs) to detect ill-formed, multi-person, and duplicate clusters. 
Using a dataset derived from operational case studies, models from the Qwen3-VL and Gemma 4 series were evaluated to assess accuracy, runtime, and qualitative reasoning.
The analysis indicated that while all models prioritize human-centric semantic features, they exhibit distinct variations in visual processing, altering attention weighting between facial sub-regions such as the eyes or lips depending on the specific error detection task. 
Performance and scaling dynamics diverged between the two series. Qwen3VL:30b demonstrated the highest consistency and accuracy across the evaluation metrics. 
Within the Qwen3-VL family, larger models achieved faster inference runtimes than smaller variants, a result attributable to their concise and direct reasoning paths. 
This work shows that VLMs function effectively as verification layers to mitigate traditional clustering errors. 
By integrating automated grouping with semantic evaluation, this methodology improves the reliability of face clustering and social network discovery in unstructured image datasets.

\bibliographystyle{ACM-Reference-Format}
\bibliography{llmCluster}
\newpage
\appendix

\section{Prompt}
\noindent
This section shows the prompts in the detection of Multi, Bad and Duplicate.

\subsection{Bad}

\begin{itemize}
    \item[] You are an expert face-clustering verification and analysis system.
    \item[] The image I am providing is a visualization of a \textbf{face cluster} exactly below:
    \begin{itemize}
        \item A rectangular grid of small, low-resolution, blurred, or pixelated face crops.
        \item All the small photos in the grid have been grouped together by a face-recognition clustering algorithm because they are believed to belong to the \textbf{same single individual}, even though they may show variations in age, pose, expression, lighting, glasses, clothing, or image quality.
    \end{itemize}
    \item[] Your task is to \textbf{detect, verify, and analyze} this face cluster, taken from the photos of an event.
    \item[] Follow these steps and output \textbf{only} in the exact JSON format shown at the end:
    \item[] \textbf{1. Faces Description}
    \begin{itemize}
        \item List the description of the faces across the grid: genders, estimated age group, ethnicity/appearance (e.g., East Asian male, etc.), face shape, eye shape, nose, mouth, hair (color/style if visible), any consistent accessories (glasses, facial hair, etc.), and other distinctive features.
    \end{itemize}
    \item[] \textbf{2. Variations Observed}
    \begin{itemize}
        \item List the main differences visible across the grid (different expressions, lighting, background etc.).
    \end{itemize}
    \item[] \textbf{3. Image Quality Assessment}
    \begin{itemize}
        \item Assess the overall perceptual quality of the faces in the cluster. Consider whether they are recognizable, or other issues that would make all faces unrecognizable.
    \end{itemize}
    \item[] If there are more than 1 person, or the person description are inconsistent, or the image quality is too low to tell these, flag as "bad": "Y".
    \item[] If some faces in a cluster are blurry but most are clear and recognizable, then flag as "bad": "N".
\end{itemize}

\textbf{Output ONLY in this exact JSON format (no extra text, no markdown, no explanations outside the JSON):}
\begin{verbatim}
{
  "person_description": ["Detailed one-paragraph description of the individual"],
  "variations_observed": ["bullet list of variations seen in the grid"],
  "image_quality": ["brief assessment of overall perceptual quality..."],
  "bad": "Y/N"
}
\end{verbatim}

\textit{Now analyze the attached image as a face cluster.}

\subsection{Bad Simple Prompt}
\begin{itemize}
    \item[] Are all faces in the cluster from the same person? Answer in json: \{"multi": "Y/N"\}.
\end{itemize}

\subsection{Duplicate}

\begin{itemize}
    \item[] You are an expert facial description and analysis system.
    \item[] The image I am providing is a visualization of a single face, shown as a rectangular grid of small, low-resolution, blurred, or pixelated face crops. All these crops are believed to belong to the same individual.
    \item[] Your task is to analyze the face and produce a clear, unified description of the person's appearance.
    \item[] Follow these steps and output only in the exact JSON format shown at the end:
    \item[] \textbf{Face Structure}
    \begin{itemize}
        \item Create one detailed, coherent paragraph describing the individual's face by synthesizing all available views across the matrix.
    \end{itemize}
\end{itemize}

\textbf{Output ONLY in this exact JSON format (no extra text, no markdown, no explanations outside the JSON):}
\begin{verbatim}
{
  "face_structure": "Synthesized details of facial structure..."
}
\end{verbatim}

\end{document}